%% file: main_arxiv.tex
\documentclass[letterpaper,journal]{IEEEtran}
\usepackage{amsmath,amsfonts}
\usepackage{algorithmic}
\usepackage{algorithm}
\usepackage{array}
\usepackage[caption=false,font=small,labelfont=rm,textfont=rm]{subfig}
\usepackage{textcomp}
\usepackage{stfloats}
\usepackage{url}
\usepackage{verbatim}
\usepackage{graphicx}
\usepackage{cite}
\usepackage{booktabs}
\usepackage{xspace}
\usepackage{afterpage}
\usepackage[compatibility=false]{caption}
\usepackage{subcaption}
\usepackage{siunitx}
\usepackage{capt-of}

\usepackage{enumitem}
\usepackage{courier}
\usepackage{multirow}
\usepackage{makecell}
\usepackage{tabularx} 
\usepackage{amssymb}
\usepackage{bm}
\usepackage{float}
\usepackage{pifont} % for the checkmark and cross symbols
\newcommand{\cmark}{\ding{51}} % Checkmark
\newcommand{\xmark}{\ding{55}} % Cross
\usepackage{placeins}
\usepackage{tikz}
\usetikzlibrary{calc}
\usetikzlibrary{tikzmark}
\usepackage{threeparttable}

\usepackage{arydshln}

\usepackage{pgfplots}
\usepgfplotslibrary{polar}      % required for the radar
\pgfplotsset{compat=1.18}
\usepackage{xcolor}
\definecolor{cgray}{HTML}{9AA0A6}
\definecolor{cgold}{HTML}{F9AB00}
\definecolor{cblue}{HTML}{1A73E8}

\usepackage{hyperref}
\hypersetup{hidelinks}
\usepackage[capitalize]{cleveref}

\makeatletter
\DeclareRobustCommand\onedot{\futurelet\@let@token\@onedot}
\def\@onedot{\ifx\@let@token.\else.\null\fi\xspace}

\def\etal{\emph{et al}\onedot}
\makeatother

\let\titleold\title
\renewcommand{\title}[1]{\titleold{#1}\newcommand{\thetitle}{#1}}

\begin{document}

\title{FlowGuide: Future Motion-Aware Attention with \\ Hazard Anticipation for Monocular End-to-End Driving}

\author{Mona Mirzaie$^{1}$, Julie Stephany Berrio-Perez$^{2}$, Bodo Rosenhahn$^{1}$%
\thanks{$^{1}$Institute for Information Processing,
Leibniz University Hannover, Germany. Email: \texttt{mirzaie@tnt.uni-hannover.de}}%
\thanks{$^{2}$The University of Queensland, Brisbane, Australia.}}

\IEEEaftertitletext{\vspace{-16px}}
\maketitle
 
\input{sec/0_abstract_arxiv}

\input{sec/1_intro}
\input{sec/2_related_work}
\input{sec/3_method}

\input{sec/4_experiment}

\input{sec/5_conclusion}

{
    \small
    \bibliographystyle{IEEEtran}
    \bibliography{main_ieeeconf_v01}

}

\end{document}

%% file: sec/0_abstract_arxiv.tex
\begin{abstract}
Despite rapid progress in end-to-end autonomous driving, two questions often remain open for learned driving policies that map camera images directly to actions: what they attend to, and whether they anticipate the motion of other road users.
 We present FlowGuide, to the best of our knowledge the first monocular end-to-end driving model to guide attention and anticipate hazards with predicted future optical flow, without LiDAR, multi-camera setups or language models.
 Unlike prior methods that consume observed flow as an input or auxiliary task, FlowGuide forecasts multi-scale future flow and trains its spatial attention towards where motion is about to change. From the same flow prediction it derives a hazard signal, which an inference-time arbitration mechanism uses to trigger early braking. In closed-loop CARLA evaluation on the LAV routes, FlowGuide raises the driving score of its backbone by 28\% and the infraction score by 24\%, with 57\% fewer collisions with moving actors and 63\% fewer with cyclists. It shows the smallest deviation from its expert's driving performance among the compared imitation agents. With the same settings, it also outperforms the baseline on Longest6 by 24\% in driving score. Ablations attribute the gain to anticipation rather than to the flow as an extra signal. Feeding the observed flows to the backbone as input degrades driving, and supervising the flow head on observed instead of future frames removes the gain. Attention guided by the predicted future flow is grounded, covering 4$\times$ more of the traffic actors than the baseline's attention and attending, 2\,s in advance, to the actor that triggers the expert's braking. Code will be made publicly available.
\end{abstract}

%% file: sec/1_intro.tex
\section{Introduction}
\label{sec:intro}
Autonomous driving systems are typically built either as modular pipelines or as end-to-end learned policies. Modular pipelines decompose the task into perception, prediction, planning, and control~\cite{levinson2011towards}, so failures can often be traced to specific modules~\cite{tampuu2020survey,wang2022versatile}. However, they rely heavily on hand-crafted heuristics and costly re-tuning~\cite{kim2017interpretable,chen2021interpretable}. End-to-end approaches instead learn a driving policy that maps sensor observations directly to control commands~\cite{chen2024end}, with significantly less manual engineering~\cite{chen2021interpretable,wang2022versatile}. In return, they often lack explicit intermediate representations~\cite{mueller2018driving,zablocki2022explainability}, making it difficult to identify error sources or explain specific driving decisions~\cite{kim2017interpretable}. Without a mechanism to verify that the model attends to the regions most relevant to collision avoidance, this opacity poses a direct obstacle to safety~\cite{atakishiyev2025safety}. This has reinforced the perceived trade-off between driving performance and interpretability, which is central to trustworthiness and safety in autonomous driving~\cite{chen2024end}.

\begin{figure}[!t]
\includegraphics[width=\columnwidth]{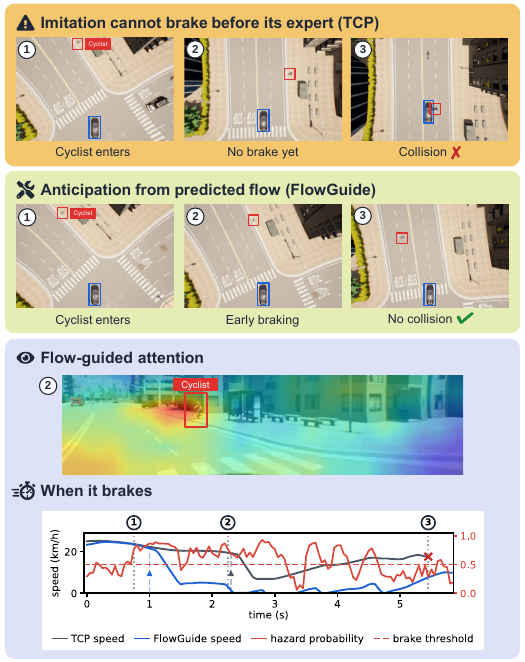}
    \caption{\small \textbf{Example of hazard anticipation in FlowGuide.} The baseline TCP (Trajectory-guided Control Prediction)~\cite{wu2022trajectory} and FlowGuide drive the same route. When the cyclist appears, FlowGuide predicts a hazard probability $p_{\mathrm{haz}}$ above the brake threshold and therefore brakes early, whereas TCP slows down later and still collides. The bottom panel shows the flow-guided attention, computed from the predicted motion, at moment~2. It highlights the cyclist and the region the cyclist is about to move into. The plot shows both speeds and $p_{\mathrm{haz}}$ over time. Triangles mark the first hard brake of each agent, and the red cross denotes the TCP collision. The top-down views are used for visualisation only and not as a model input.}
    \label{fig:teaser}
\end{figure}

While many leading end-to-end models rely on multiple sensors, some monocular policies remain competitive in closed-loop evaluation~\cite{wu2022trajectory} at a lower sensor and computational cost. Yet a monocular policy that imitates an expert from a single frame lacks an explicit representation of how surrounding actors move and where they will be next~\cite{wu2022trajectory,chen2024end}.

We address both issues by making motion explicit within the monocular pipeline, without language models, object-level annotations, or a stack of auxiliary tasks. FlowGuide forecasts multi-scale future optical flow and uses it to guide attention towards dynamic, safety-critical regions. Optical flow directly captures how scene elements move relative to the ego vehicle, which is the primary factor in collision risk, and its forecast captures where they are about to be. The same forecast therefore steers the policy’s attention and exposes it for inspection. \cref{fig:teaser} shows an example in which a cyclist crosses in front of the ego vehicle. The attention, derived from the predicted motion, highlights the cyclist and the path ahead of it. FlowGuide anticipates the hazard, brakes to a stop and waits until the cyclist has passed. In contrast, the baseline slows down 1.3\,s later, brakes only briefly, never stops and collides with the cyclist.
We investigate whether learning to predict future motion helps a monocular policy anticipate hazards, and whether that is visible in its attention. Our results show that driving performance and interpretability improve together when the policy is guided by predicted motion. Our main contributions are as follows:
\begin{itemize}[label=\textbullet, leftmargin=*, topsep=2pt, itemsep=2pt, parsep=0pt]
    \item We propose FlowGuide, a monocular end-to-end driver in which predicted multi-scale future optical flow serves as motion-aware attention on the trajectory and control branches.
    \item The same predicted flow feeds a hazard head that anticipates braking within 2\,s, trained only on the expert's brake signal, and an arbitration that converts the hazard probability into early braking.
    \item We introduce an evaluation protocol that tests whether attention anticipates the driving decision, measuring it on the actor that triggers the expert's brake up to 2\,s in advance.
    \item In closed-loop evaluations on the LAV~\cite{chen2022learning} and Longest6~\cite{chitta2022transfuser} benchmarks, FlowGuide comes closest to its expert's performance among the compared imitation agents, and ablations trace this to anticipation, not to flow as an extra input.

\end{itemize}

%% file: sec/2_related_work.tex
\section{Related Work}
\label{sec:re-works}
\textbf{End-to-End Autonomous Driving.}
A well-established line of methods, including TransFuser~\cite{chitta2022transfuser}, TransFuser++~\cite{jaeger2023hidden}, and InterFuser~\cite{shao2023safety}, fuses features across sensors with transformers, and the recent LEAD~\cite{nguyen2026lead} continues it with TransFuser v6. Language-based methods such as SimLingo~\cite{renz2025simlingo} integrate vision-language reasoning with trajectory generation. Although effective, both lines typically require multi-camera inputs, LiDAR, or billion-parameter language backbones, whose sensor cost~\cite{tampuu2020survey} or inference latency limits on-vehicle deployment~\cite{jiang2025survey}. Interest in plain camera-based models has grown in response~\cite{renz2025simlingo}. Among them, TCP (Trajectory-guided Control Prediction)~\cite{wu2022trajectory} outperformed many multi-sensor methods at the time of its release and remains a standard monocular baseline~\cite{jia2024bench2drive}. Inspired by this, FlowGuide improves interpretability and safety in a monocular setting by injecting motion understanding solely through optical flow.
\newline \textbf{Interpretability in End-to-End Driving.} A growing body of work uses large language models (LLMs) and vision-language models (VLMs) for interpretable driving, in both open-loop~\cite{xu2024drivegpt4} and closed-loop~\cite{renz2025simlingo} settings. However, linguistic explanations do not inherently ensure that the model attends to collision-critical regions, as VLMs exhibit known limitations in spatial grounding~\cite{tian2025drivevlm} and may hallucinate scene descriptions in safety-critical situations~\cite{zhou2026opendrivevla}.
Attention-based models reveal internal reasoning by highlighting salient regions~\cite{kim2017interpretable}. VLM-E2E~\cite{liu2026vlm} uses VLM-derived attention cues to enhance bird's-eye-view (BEV) features. DTCP~\cite{mirzaie2025interpretable} adds feature diversity constraints to encourage sparse, localised activations in a monocular policy. Porres~\etal~\cite{porres2024guiding} supervise self-attention with pre-computed semantic masks and improve driving in low-data regimes. Yet none of these methods derive their attention from the motion of surrounding traffic participants, the factor most directly linked to collision risk. FlowGuide instead grounds attention in predicted future motion from RGB alone, without semantic masks, object-level annotations or language models. We quantify interpretability with Shared Interest metrics~\cite{boggust2022shared} against the boxes of traffic actors and with the attention mass on the actor the expert brakes for, so grounding is measured on the actors that matter for collision avoidance. Beyond attention, InterFuser~\cite{shao2023safety} applies a rule-based safety controller on top of its interpretable object density map. Our hazard arbitration is instead triggered by the planner's own anticipation of an upcoming braking need, learned from expert braking without object-level supervision.
\newline \textbf{Optical Flow for Driving and Motion Understanding.} Optical flow provides an explicit motion representation crucial for understanding dynamic scenes. Hu~\etal~\cite{hu2020multi} improve steering and speed estimation with self-supervised flow features. 
Wang~\etal~\cite{wang2021learning, wang2021end} distil planning policies from a teacher that takes optical flow as an extra input.
FlowFuser~\cite{mannocci2025drive} adds an observed-flow decoder as an auxiliary task to TransFuser, aimed at collisions with moving agents. All of these methods rely on observed flow, computed between past frames, which enters the policy as an input, an auxiliary target, or a distillation signal. 
Forecasting has been applied to other quantities: future semantic maps in IVMP~\cite{wang2021learning}, future latent features in LAW~\cite{li2025enhancing}, and latent scene flow dynamics in FlowAD~\cite{guo2026flowad}. However, these forecasts serve as planning inputs or auxiliary targets rather than as a signal that decides where the policy looks. FlowGuide instead forecasts future optical flow and uses it as the attention signal that weights image features towards the actors about to pose a collision risk. This keeps the motion estimate inspectable and makes the difference between observed and future flow testable (\cref{subsec:ablation_study}).

%% file: sec/3_method.tex
\section{Method}\label{subsec:method}
% \subsection{Overview}\label{subsec:overview}
\begin{figure*}[t]
\includegraphics[width=\textwidth]{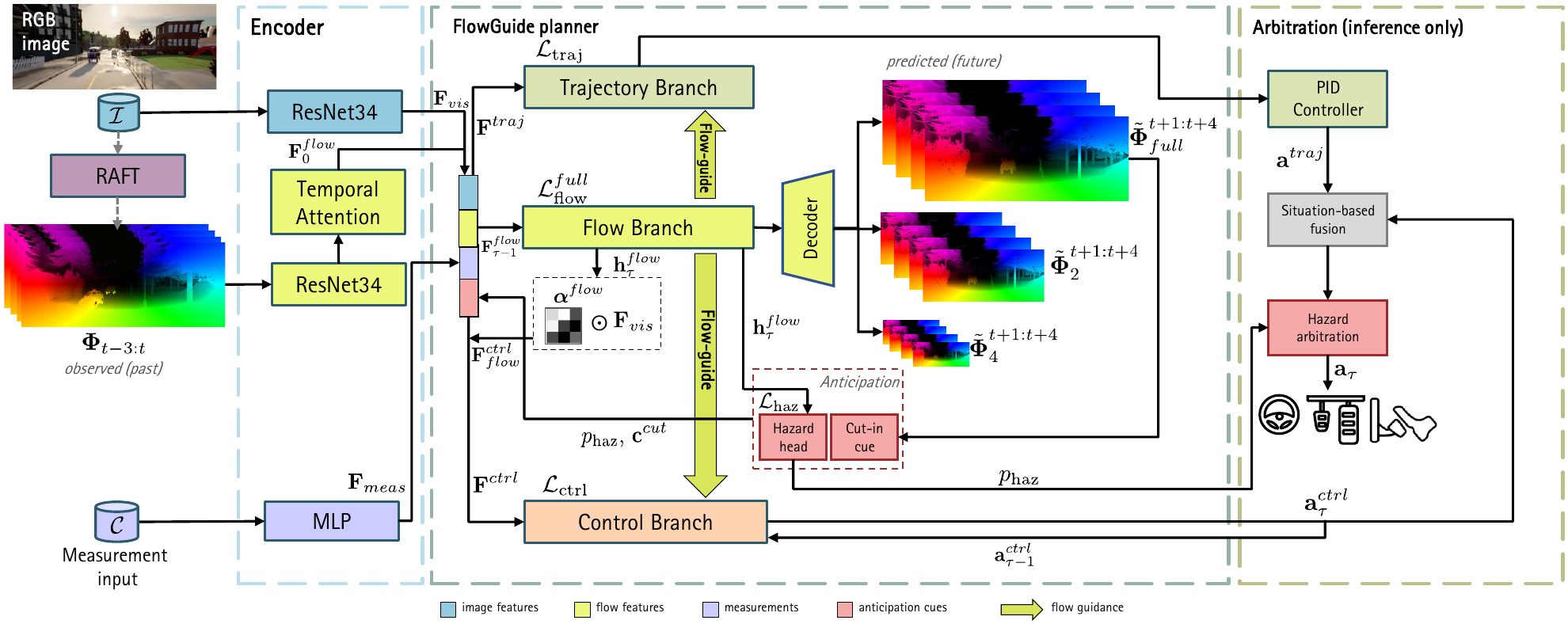}
    \captionof{figure}{\small \textbf{Overview of FlowGuide.} The flow branch predicts the future flows $\tilde{\boldsymbol{\Phi}}^{t+1:t+4}$ at three scales. It also produces a flow-guided attention map $\boldsymbol{\alpha}^{flow}$ that weights the visual features $\mathbf{F}_{vis}$; the weighted features reach both branches (green arrows). A hazard head estimates the probability $p_{\mathrm{haz}}$ of an expert brake within the horizon. Together with the cut-in cue $\mathbf{c}^{cut}$, it is fed to the trajectory and control branches as an additional input (red). The trajectory branch predicts waypoints and the control branch predicts the action $\mathbf{a}^{ctrl}$ directly. At inference, PID controllers convert the waypoints into the action $\mathbf{a}^{traj}$, which is fused with $\mathbf{a}^{ctrl}$. A rule-based hazard arbitration then reduces throttle and escalates braking when $p_{\mathrm{haz}}$ is high, yielding the final control command $\mathbf{a}_{\tau}$ of the current step.}
    \label{fig:flowguide}
\end{figure*}
We consider closed-loop urban driving along a given route. At each step, the policy maps a front-camera image $\mathcal{I}$ and the measurement inputs $\mathcal{C}$ (navigation command, velocity, target point) to an action $\mathbf{a}$ of steering, throttle and brake. It is trained by imitation learning (IL) on the recorded actions and waypoints of a privileged expert, which has access to the ground-truth simulator state.
\cref{fig:flowguide} shows FlowGuide, a monocular driving model with three parts. A flow branch forecasts the optical flow of the next 2\,s and derives attention maps from it. The FlowGuide planner is guided by these maps in its trajectory and control branches. From the predicted-motion state, it reads a hazard probability. At inference, a hazard arbitration turns this probability into early braking. The predicted motion thus decides where the policy looks and when it brakes. We instantiate the planner on TCP~\cite{wu2022trajectory} as our testbed, chosen for its minimal reliance on extra modules, proven effectiveness on the CARLA Leaderboard 1.0~\cite{carla_leaderboard} and use of the reinforcement learning (RL) expert Roach~\cite{zhang2021end}. 

\subsection{Flow Branch} \label{subsec:flow_branch}
\textbf{Inputs and targets.} The flow branch takes the most recent flows $\boldsymbol{\Phi}_{t-3:t}$, computed with RAFT~\cite{teed2020raft} between image frames 0.5\,s apart, and is supervised on the flows of the next $T{=}4$ frames, $\boldsymbol{\Phi}_{t+1:t+4}$.

\textbf{Flow-guided attention.} Each observed flow is encoded by a ResNet-34, and a temporal attention module aggregates the encodings into the motion embedding $\mathbf{F}_0^{flow}$. The image encoder yields the feature map $\mathbf{F}_{vis}$. A learned projection $\psi_{att}$ turns $\mathbf{F}_0^{flow}$ into an attention map $\boldsymbol{\alpha}^{flow}$. It pools $\mathbf{F}_{vis}$ over the spatial cells $(h,w)$, weighted towards where the motion points, resulting in the flow-attended feature $\mathbf{F}^{ctrl}_{flow}$:
\begin{align}
\boldsymbol{\alpha}^{flow} &= \mathrm{softmax}\big(\psi_{att}(\mathbf{F}_0^{flow})\big), \\
\mathbf{F}^{ctrl}_{flow} &= \textstyle\sum_{h,w} \boldsymbol{\alpha}^{flow}(h,w)\,\mathbf{F}_{vis}(h,w).
\end{align}

\textbf{Future rollout.} A GRU rolls its hidden state, the motion state $\mathbf{h}_{\tau}^{flow}$, forward over the $T$ future steps $\tau$ and produces an attention map per step with a second learned projection $\psi_{att}^{fut}$:
\begin{align}
\mathbf{h}_{\tau}^{flow} &= \mathrm{GRU}_{flow}\big(\mathbf{F}_{\tau-1}^{flow}, \mathbf{h}_{\tau-1}^{flow}\big), \\
\boldsymbol{\alpha}_{\tau}^{flow} &= \mathrm{softmax}\big(\psi_{att}^{fut}(\mathbf{h}_{\tau}^{flow})\big).
\end{align}
The rollout starts from $\mathbf{F}_0^{flow}$ fused with $\mathbf{F}^{ctrl}_{flow}$, so $\mathbf{h}^{flow}_{\tau}$ carries the flow-attended image content. At each step, $\mathbf{F}_{\tau}^{flow}$ is updated from the motion state $\mathbf{h}_{\tau}^{flow}$. A multi-scale decoder $\mathcal{D}_{flow}$ then predicts the change of flow relative to the current flow $\boldsymbol{\Phi}_t$ from the predicted motion and the visual information, namely $\mathbf{F}_{\tau}^{flow}$ and the image feature map weighted by the future flow attention, $\boldsymbol{\alpha}_{\tau}^{flow} \odot \mathbf{F}_{vis}$. Adding this change to $\boldsymbol{\Phi}_t$ gives the future flows $\tilde{\boldsymbol{\Phi}}^{t+\tau}_{4}, \tilde{\boldsymbol{\Phi}}^{t+\tau}_{2}, \tilde{\boldsymbol{\Phi}}^{t+\tau}_{full}$ at three scales (quarter, half and full resolution). Predicting the change cancels most of the ego-motion field, so the branch concentrates on the motion of other actors. The final state $\mathbf{h}_{T}^{flow}$ summarises the predicted motion over the horizon.

\subsection{FlowGuide Planner} \label{subsec:planner}
\textbf{Anticipation cues.} A hazard head reads $\mathbf{h}_{T}^{flow}$ and predicts $p_{\mathrm{haz}}$, the probability that the expert will start braking for another traffic participant within the 2\,s horizon. The head is trained with binary onset labels derived from the expert's brake signal for other actors. While the ego vehicle is driving, the label is $1$ on the 4 frames (2\,s) before the expert starts to brake, and $0$ otherwise. The head thus learns to anticipate the expert's braking, instead of only imitating it at the moment of braking. This brake signal is part of the released dataset and already enters the backbone's own action loss, so the hazard head needs no object or collision annotations. We also compute a cut-in cue $\mathbf{c}^{cut}$, the mean horizontal motion towards the image centre in the lower half of each predicted flow $\tilde{\boldsymbol{\Phi}}^{t+\tau}$. It complements the learned $p_{\mathrm{haz}}$ with a direct measurement of motion entering the ego path.
The two anticipation cues enter the planner jointly as $\mathbf{c}^{ant} = \psi_{cue}\big([p_{\mathrm{haz}}; \mathbf{c}^{cut}]\big)$, with a learned projection $\psi_{cue}$.

\textbf{Trajectory branch.} The backbone concatenates the image feature $\mathbf{F}_{vis}$ with the measurement embedding $\mathbf{F}_{meas}$. We append the motion embedding $\mathbf{F}_0^{flow}$, a linear projection $\bar{\mathbf{h}}^{flow}$ of the predicted motion state $\mathbf{h}_{T}^{flow}$ and the anticipation cues $\mathbf{c}^{ant}$:
\begin{equation}
\mathbf{F}^{traj} = \mathrm{MLP}_{traj}\big([\mathbf{F}_{vis}; \mathbf{F}_{meas}; \mathbf{F}_0^{flow}; \bar{\mathbf{h}}^{flow}; \mathbf{c}^{ant}]\big),
\end{equation}
which initialises the backbone's waypoint GRU. PID controllers then convert the predicted waypoints into the action $\mathbf{a}^{traj}$. The flow-attended image content reaches this branch through $\bar{\mathbf{h}}^{flow}$.

\textbf{Control branch.} The backbone pools $\mathbf{F}_{vis}$ with a measurement-conditioned attention into $\mathbf{F}^{ctrl}_{cnn}$. We fuse the flow-attended feature $\mathbf{F}^{ctrl}_{flow}$ through a residual gate $g$ and append $\bar{\mathbf{h}}^{flow}$ and $\mathbf{c}^{ant}$:
\begin{align}
\mathbf{F}^{ctrl}_{fuse} &= \mathbf{F}^{ctrl}_{cnn} + g\big([\mathbf{F}^{ctrl}_{cnn}; \mathbf{F}^{ctrl}_{flow}]\big), \\
\mathbf{F}^{ctrl} &= \mathrm{MLP}_{ctrl}\big([\mathbf{F}^{ctrl}_{fuse}; \mathbf{F}_{meas}; \bar{\mathbf{h}}^{flow}; \mathbf{c}^{ant}]\big).
\end{align}
The backbone's control modules (control GRU, trajectory-guided attention~\cite{wu2022trajectory} and Beta-distribution policy head~\cite{zhang2021end}) then turn $\mathbf{F}^{ctrl}$ into the action $\mathbf{a}^{ctrl}_{\tau}$.

\subsection{Hazard Arbitration (inference only)} \label{subsec:arbitration}
The hazard head anticipates the expert's brake. However, imitation trains the planner to reproduce the expert's action at each frame, so braking before the expert is penalised. Turning the anticipation into earlier braking therefore requires an explicit rule at inference. As in the backbone~\cite{wu2022trajectory}, a situation-based fusion first averages $\mathbf{a}^{traj}$ and $\mathbf{a}^{ctrl}_{\tau}$, with weights that depend on whether the ego vehicle is turning. When $p_{\mathrm{haz}}$ exceeds a threshold $\theta_{\mathrm{haz}}$, the hazard arbitration overrides this fused action by cutting the throttle and applying the brake of the control branch for the 2\,s horizon. The brake becomes stronger the longer the hazard persists. The result is the executed action $\mathbf{a}_\tau$. The arbitration uses no privileged state and no additional perception module. The threshold $\theta_{\mathrm{haz}}$ balances missed hazards against unnecessary stops.

\subsection{Training} \label{subsec:training}

\textbf{Objective.} The loss has three parts:
\begin{equation}
\mathcal{L} = \mathcal{L}_{\mathrm{base}} + \mathcal{L}_{\mathrm{flow}}^{full} + \lambda_{\mathrm{haz}}\,\mathcal{L}_{\mathrm{haz}},
\label{eq:all_losses_compact}
\end{equation}
where $\mathcal{L}_{\mathrm{base}}$ denotes the baseline losses (\cref{eq:baseline_losses}) and $\mathcal{L}_{\mathrm{flow}}^{full}$ the flow-guided losses. The hazard loss $\mathcal{L}_{\mathrm{haz}}$, weighted by $\lambda_{\mathrm{haz}}$, is a binary cross-entropy between $p_{\mathrm{haz}}$ and the onset label derived from the expert's brake signal (\cref{subsec:planner}), with the positive class up-weighted to counter the class imbalance.

\textbf{Two phases.} Training proceeds in two phases. In Phase A, the flow branch is trained with $\mathcal{L}_{\mathrm{flow}}^{full}$ while the planner, initialised from the trained backbone, is frozen. In Phase B, all components are trained jointly with the full objective of \cref{eq:all_losses_compact}.

\textbf{Baseline losses.} Following TCP, common baseline losses are employed for trajectory planning and control, including the waypoint loss $\mathcal{L}_{\mathrm{traj}}$~\cite{chen2020learning, chitta2022transfuser}, the control action loss $\mathcal{L}_{\mathrm{ctrl}}$~\cite{zhang2021end, jia2023think} and the auxiliary losses $\mathcal{L}_{\mathrm{aux}}$ for feature matching to the expert, speed regression and value regression~\cite{zhang2021end, codevilla2019exploring}:
\begin{equation}
\mathcal{L}_{\mathrm{base}}= \lambda_{\mathrm{traj}} \mathcal{L}_{\mathrm{traj}}+\lambda_{\mathrm{ctrl}} \mathcal{L}_{\mathrm{ctrl}}+\lambda_{\mathrm{aux}} \mathcal{L}_{\mathrm{aux}}.
\label{eq:baseline_losses}
\end{equation}
The weights $\lambda_{\mathrm{traj}}$, $\lambda_{\mathrm{ctrl}}$ and $\lambda_{\mathrm{aux}}$ follow~\cite{wu2022trajectory}.

\textbf{Flow-guided losses.} $\mathcal{L}_{\mathrm{flow}}^{full} = \lambda_{\mathrm{flow}}\,\mathcal{L}_{\mathrm{flow}} + \lambda_{\mathrm{att}}\,\mathcal{L}_{\mathrm{att}}$ combines a prediction loss and an attention loss, weighted so that flow prediction contributes at the same magnitude as the driving losses. The prediction loss supervises the decoder at the three scales $s$ and the $T$ future steps:
\begin{equation}
\mathcal{L}_{\mathrm{flow}} = \sum_{\tau=1}^{T} w_\tau \sum_{s} \lambda_s\, \rho\!\left(\tilde{\boldsymbol{\Phi}}^{t+\tau}_{s} - \boldsymbol{\Phi}^{t+\tau}_{s}\right),
\end{equation}
where $\rho(x) = \sqrt{x^2 + \epsilon^2}$ is the Charbonnier penalty with a small constant $\epsilon$, $\lambda_s$ weights the scales and $w_\tau$ decays over the horizon. Because the decoder predicts the change relative to $\boldsymbol{\Phi}_t$, the loss acts on that change rather than on the ego-motion field. Cells with moving targets are weighted higher, so actors are not drowned out by the static background. 
The attention loss pulls each map towards the regions where motion is about to change. Its target $\mathbf{q}_\tau$ is the magnitude of the flow change $\|\boldsymbol{\Phi}_{t+\tau} - \boldsymbol{\Phi}_t\|$, pooled to the attention grid and normalised to a distribution. The loss computes the cross-entropy of the current and future attention maps with their corresponding targets:
\begin{equation}
\mathcal{L}_{\mathrm{att}} = \mathrm{CE}\big(\mathbf{q}_1, \boldsymbol{\alpha}^{flow}\big) + \sum_{\tau=1}^{T} \mathrm{CE}\big(\mathbf{q}_\tau, \boldsymbol{\alpha}_\tau^{flow}\big).
\end{equation}
The target comes from the flows alone, so the attention is supervised without boxes or masks.

%% file: sec/4_experiment.tex
\section{Experiments and Results}
\label{sec:exps}
\subsection{Experiment Setup} \label{subsec:exps_setup}
\textbf{Data and simulator.} Our experiments use CARLA 0.9.10.1~\cite{dosovitskiy2017carla} with the released TCP dataset and the Roach expert model~\cite{zhang2021end}, so that TCP and FlowGuide learn from identical demonstrations. A newer simulator or benchmark would require regenerating the data with a different expert and retraining both models, which is a separate study. TCP nevertheless remains a monocular reference in recent benchmarks such as Bench2Drive~\cite{jia2024bench2drive}. The dataset~\cite{wu2022trajectory} comprises 420\,K frames from 8 towns under varying weather. Training uses 189\,K frames from 4 towns, and the remaining 4 towns serve for checkpoint selection. For the interpretability analysis, we re-collect the validation data using the same expert, additionally saving 2D bounding boxes of traffic actors and the expert's braking reason. The 44\,K frames in which an actor is visible form the analysis set.
\newline \indent \textbf{Implementation.} Phase A trains the flow branch for 25 epochs and Phase B all components for 22 epochs. At test time, FlowGuide computes RAFT flow online from the same camera stream as TCP and uses no other sensor (\cref{subsec:cost}).
\newline \indent \textbf{Metrics and protocol.} Driving performance is evaluated in closed loop with the standard CARLA leaderboard metrics~\cite{carla_leaderboard}: Driving Score (DS), Route Completion (RC) and Infraction Score (IS). RC is the fraction of the route that is completed, while IS starts at 1.0 and decreases with every infraction. DS is RC weighted by IS per route, balancing route completion and safety. 
All our results are averaged over 3 runs; where given, $\pm$ denotes the standard deviation. Significance is assessed with paired bootstrap and permutation tests over the routes, and a difference is called significant if both give $p<0.05$. All settings are fixed on validation routes outside of both benchmarks, including the arbitration threshold $\theta_{\mathrm{haz}} = 0.5$ (a trade-off between missed hazards and unnecessary stops).
\newline \indent \textbf{Benchmarks.} Our approach is evaluated on the LAV~\cite{chen2022learning} and Longest6~\cite{chitta2022transfuser} route sets. The LAV benchmark comprises 16 route configurations in the unseen Towns 02 and 05, under 4 weather conditions with the leaderboard's adversarial scenarios~\cite{carla_leaderboard}. The Longest6 benchmark consists of 36 long routes across Towns 01 to 06, evaluated in dense traffic under 6 weather and daylight conditions. The online CARLA Leaderboard is permanently closed; therefore, we evaluate our models locally under the same LAV and Longest6 protocols on which the compared methods report.
\newline \indent \textbf{Baselines.} Our controlled comparison is the reproduced TCP~\cite{wu2022trajectory}, run under the same protocol as FlowGuide. No official pretrained TCP model is publicly available (also noted in~\cite{Zhang_2023_CVPR}), so we retrain it with its released code and training configuration. Our reproduction reaches $53.2 \pm 3.2$ DS on the LAV benchmark against the published score of $57.0 \pm 1.9$~\cite{wu2022trajectory}, a difference that is common when the same model is retrained in CARLA~\cite{chitta2022transfuser, jaeger2023hidden}. In any case, FlowGuide is initialised from the weights of our TCP reproduction, so the comparison stays fair. For reference, we also list several leading methods with reported numbers from the literature. \textbf{InterFuser}~\cite{shao2023safety} fuses multi-view cameras and LiDAR with a transformer to predict waypoints, density maps, and traffic rules. \textbf{TransFuser}~\cite{chitta2022transfuser} fuses image and LiDAR BEV features via multi-scale transformers for auto-regressive waypoint prediction. \textbf{TransFuser++}~\cite{jaeger2023hidden} refines it by addressing target-point shortcuts and waypoint averaging biases. 
\textbf{LAV}~\cite{chen2022learning} plans trajectories on BEV features from multi-view images and LiDAR. \textbf{CaT}~\cite{Zhang_2023_CVPR} distils a privileged BEV teacher into an image-based student through feature alignment. \textbf{FeD}~\cite{zhang2024feedback} transfers the knowledge of a BEV agent to an LLM policy that predicts waypoints from a single front camera with language feedback. Since these agents imitate different experts, we group them by expert in the tables, as the expert bounds what imitation can reach.

\subsection{Attention Metrics} \label{subsec:att_metrics}
We score attention on the analysis set (\cref{subsec:exps_setup}) against the bounding boxes of traffic actors (vehicles, motorcyclists, cyclists, pedestrians). Each attention map is binarised with the same fixed threshold~\cite{mirzaie2025interpretable} into a saliency set $S$ and compared with the boxes $G$ of all traffic actors using the Shared Interest metrics~\cite{boggust2022shared}:
\begin{equation}
\mathrm{IoU}=\frac{|G \cap S|}{|G \cup S|}, \quad
\mathrm{GTC}=\frac{|G \cap S|}{|G|}, \quad
\mathrm{SC}=\frac{|G \cap S|}{|S|},
\end{equation}
where GTC is the recall (the share of actor pixels the map covers) and SC the precision (the share of salient pixels on actors). Since attention maps may carry a centre bias, we also report the lift on the braking actor. This is the actor for which the expert starts braking within the next 2\,s, with its class given by the expert's logged braking reason. The lift is the attention mass on that braking actor's box divided by that of the model's own average map, so a lift of 1 means no preference for the actor. For TCP, which has no flow attention, we evaluate its trajectory-guided attention, which selects the image features for its action prediction.

\subsection{Driving Performance Comparison} 
\label{subsec:benchmark_leaderboard}

\begin{table}[!t]
\caption{\small Driving performance on the LAV benchmark, grouped by expert: Roach (RL-based, privileged) and rule-based. The rule-based group is listed for reference only. FlowGuide has the smallest DS and IS deviation from its expert. The \emph{Expert} rows indicate upper bounds for IL agents. Best results per expert category in \textbf{bold}.}

  \label{tab:benchmark_lav_DS}
  \centering
  \setlength{\tabcolsep}{5pt}
  \resizebox{\columnwidth}{!}{
  \begin{threeparttable}
  \begin{tabular}{l c c c c c c c}
    \toprule
    \multirow{2}{*}{\textbf{Method}} &
    \multicolumn{2}{c}{\textbf{Sensors}} &
    \multirow{2}{*}{\textbf{LLM}} &
    \multirow{2}{*}{\makecell{\textbf{Aux.}\\\textbf{T. R.}}} &
    \multirow{2}{*}{\makecell{\textbf{DS}\\(\%) $\uparrow$}} &
    \multirow{2}{*}{\makecell{\textbf{RC}\\(\%) $\uparrow$}} &
    \multirow{2}{*}{\makecell{\textbf{IS}\\$[0,1]$ $\uparrow$}} \\
    \cmidrule(lr){2-3}
    & \#C & L & & & & & \\
    \midrule
     \emph{Roach Expert} \cite{zhang2021end}\textsuperscript{$\ddagger$} & — & — & — & — & 77.96 & 98.35 & 0.79 \\
    \addlinespace[0.2em] \cdashline{1-8} \addlinespace
     TCP \cite{wu2022trajectory}\textsuperscript{\textdagger} & 1 & \xmark & \xmark & \xmark & 53.20 & 84.86 & 0.63 \\
     FlowGuide (\textbf{ours}) & 1 & \xmark & \xmark & \xmark & \textbf{68.17} & \textbf{88.94} & \textbf{0.78} \\
    \addlinespace
    \cline{1-8}
    \addlinespace
     \emph{Rule-based Expert} \cite{jaeger2023hidden} & — & — & — & — & 94 & 95 & 0.99 \\
    \addlinespace[0.2em] \cdashline{1-8} \addlinespace
     TransFuser \cite{chitta2022transfuser}\textsuperscript{$\S$} & 1 & \cmark & \xmark & \xmark & 39.00 & 84.00 & 0.46 \\
     LAV \cite{chen2022learning} & 4 & \cmark & \xmark & \cmark & 45.20 & 91.55 & 0.49 \\
     InterFuser \cite{shao2023safety}\textsuperscript{$*$} & 4 & \cmark & \xmark & \cmark & 44.27 & 59.22 & 0.67 \\
     CaT \cite{Zhang_2023_CVPR} & 3 & \xmark & \xmark & \xmark & 66.70 & 92.14 & 0.73 \\
     TransFuser++ \cite{jaeger2023hidden} & 1 & \cmark & \xmark & \cmark & 70.00 & \textbf{99.00} & 0.70 \\
     FeD \cite{zhang2024feedback} & 1 & \xmark & \cmark & \xmark & \textbf{81.60} & 97.60 & \textbf{0.84} \\
    \bottomrule
  \end{tabular}
  \begin{tablenotes}[para,flushleft]
      \footnotesize
      \textsuperscript{\textdagger}\,Our reproduction.\; \textsuperscript{$\ddagger$}\,Reported by \cite{mirzaie2025interpretable}.\; \textsuperscript{$\S$}\,Single-camera reproduction by \cite{jaeger2023hidden}.\; \textsuperscript{*}\,Reported by \cite{zhang2024feedback}.\;
      —: no onboard sensors at test; policy uses privileged simulator state.\\
      \footnotesize \textit{Abbreviations:} Cameras (C), LiDAR (L), Traffic Rules (T. R.).
    \end{tablenotes}
  \end{threeparttable}
  }
\end{table}

\begin{table}[!t]
  \caption{\small Infraction details on the LAV benchmark (per km).}
  \label{tab:lav_bench_infracs}
  \centering
  \resizebox{\columnwidth}{!}{%
  \begin{threeparttable}
  \begin{tabular}{@{} l c c c c c c c c c @{}}
    \toprule
    \textbf{Method} &
    \makecell{\textbf{Ped}\\\#/km $\downarrow$} &
    \makecell{\textbf{Veh}\\\#/km $\downarrow$} &
    \makecell{\textbf{Stat}\\\#/km $\downarrow$} &
    \makecell{\textbf{Red}\\\#/km $\downarrow$} &
    \makecell{\textbf{Stp}\\\#/km $\downarrow$} &
    \makecell{\textbf{Off}\\\#/km $\downarrow$} &
    \makecell{\textbf{Dev}\\\#/km $\downarrow$} &
    \makecell{\textbf{TO}\\\#/km $\downarrow$} &
    \makecell{\textbf{Blk}\\\#/km $\downarrow$} \\
    \midrule
    \makecell[l]{\emph{Roach}\\\emph{Expert} \cite{zhang2021end}\textsuperscript{$\ddagger$}} & 0.00 & 0.08 & 0.00 & 0.00 & 0.00 & 0.00 & 0.00 & 0.02 & 0.01 \\
    \addlinespace[0.2em] \cdashline{1-10} \addlinespace
    TCP \cite{wu2022trajectory}\textsuperscript{\textdagger} & 0.00 & 0.09 & 0.07 & 0.02 & 0.13 & 0.00 & 0.00 & \textbf{0.07} & 0.09 \\
    \makecell[l]{FlowGuide\\(\textbf{ours})} & 0.00 & \textbf{0.03} & \textbf{0.02} & 0.02 & \textbf{0.07} & 0.00 & 0.00 & 0.11 & \textbf{0.00} \\
    \addlinespace[2pt]
    \bottomrule
  \end{tabular}
  \begin{tablenotes}[para,flushleft]
    \footnotesize
    \textsuperscript{\textdagger}\,Our reproduction.\; \textsuperscript{$\ddagger$}\,Reported by \cite{mirzaie2025interpretable}.\\
    \textit{Abbreviations:} Pedestrian Collisions (Ped), Vehicle Collisions (Veh, incl.\ two-wheelers), Static Layout Collisions (Stat), Red Light Violations (Red), Stop Sign Violations (Stp), Off Road Driving (Off), Route Deviation (Dev), Route Timeouts (TO), Agent Blocked (Blk).
  \end{tablenotes}
  \end{threeparttable}%
  }
\end{table}

\cref{tab:benchmark_lav_DS} reports the LAV benchmark. FlowGuide improves on its backbone by +15.0 DS (+28\%) and +0.15 IS (+24\%), both at $p<0.01$, with higher RC (+4.1). The gain therefore comes from driving further with fewer infractions, not from stopping early. From a single camera, FlowGuide brings the infraction score to the level of its privileged expert (0.78 vs 0.79). It also closes 60\% of TCP's DS gap to this expert (24.8 to 9.8), the smallest one among all IL agents in the table. The agents of the rule-based group are listed for reference only and are not directly comparable with the monocular FlowGuide.
They imitate a stronger expert (94 vs 78 DS), are trained on different and often larger datasets (TransFuser++ uses a 3$\times$ larger dataset~\cite{jaeger2023hidden}), and rely on additional sensors or an LLM. Nevertheless, only one of them attains a higher IS. Motion anticipation from one camera thus provides safety that otherwise comes with heavier setups.

Per kilometre (\cref{tab:lav_bench_infracs}), FlowGuide cuts collisions with vehicles and with the static layout to about a third of TCP's rates, and collides with vehicles at less than half the rate of its own privileged expert. The one rate that rises is route timeouts, the cost of a policy that brakes for a hazard instead of driving through it and waits until it has passed. Nevertheless, RC still rises and fewer routes end early overall, as blocked episodes decrease at the same time (0.09 to 0.00).

\begin{table}[!t]
  \caption{\small Longest6 benchmark, with the same FlowGuide settings as on LAV. TransFuser++ is listed for reference only. FlowGuide reaches the highest IS of all IL agents, above its own expert, using only a monocular camera.}
  \label{tab:benchmark_longest6}
  \centering
  \setlength{\tabcolsep}{5pt}
  \resizebox{0.8\columnwidth}{!}{
  \begin{threeparttable}
  \begin{tabular}{l c c c}
    \toprule
    \textbf{Method} & \makecell{\textbf{DS}\\(\%) $\uparrow$} & \makecell{\textbf{RC}\\(\%) $\uparrow$} & \makecell{\textbf{IS}\\$[0,1]$ $\uparrow$} \\
    \midrule
    \emph{Roach Expert}~\cite{zhang2021end}\textsuperscript{$*$} & $60 \pm 2$ & $86 \pm 1$ & $0.69 \pm 0.03$ \\
    \addlinespace[0.2em] \cdashline{1-4} \addlinespace
    TCP \cite{wu2022trajectory}\textsuperscript{\textdagger} & $46 \pm 1$ & $62 \pm 2$ & $0.76 \pm 0.00$ \\
    FlowGuide (\textbf{ours}) & $57 \pm 1$ & $73 \pm 1$ & $\textbf{0.80} \pm 0.00$ \\
    \addlinespace
    \cline{1-4}
    \addlinespace
    \emph{Rule-based Expert} \cite{jaeger2023hidden} & $81 \pm 3$ & $90 \pm 1$ & $0.91 \pm 0.04$ \\
    \addlinespace[0.2em] \cdashline{1-4} \addlinespace
    TransFuser++~\cite{jaeger2023hidden} & $\textbf{69} \pm 0$ & $\textbf{94} \pm 2$ & $0.72 \pm 0.01$ \\
    \bottomrule
  \end{tabular}
  \begin{tablenotes}[para,flushleft]
    \footnotesize \textsuperscript{\textdagger}\,Our reproduction. \textsuperscript{*}\,Reported by \cite{Zhang_2023_CVPR}.
  \end{tablenotes}
  \end{threeparttable}
  }
\end{table}

\cref{tab:benchmark_longest6} shows the results on the Longest6 benchmark, with TransFuser++, the best method reported in~\cite{jaeger2023hidden}, listed for reference. FlowGuide improves over TCP by +11 DS (+24\%) and +11 RC while also raising IS, and has the smallest deviation from its expert of all agents (3 DS). The gain thus carries over to a second benchmark under a different route set and traffic density.

\begin{table}[!t]
  \caption{\small Vehicle collisions on LAV broken down by class (rounded mean over 3 runs). \footnotesize \textsuperscript{\textdagger}\,Our reproduction.}
  \label{tab:lav_collisions}
  \centering
  \setlength{\tabcolsep}{5pt}
  \begin{tabular}{@{} l c c c c @{}}
    \toprule
    \textbf{Method} & \textbf{Cyclist} & \textbf{Motorcyclist} & \textbf{Car} & \textbf{Total} \\
    \midrule
    TCP~\cite{wu2022trajectory}\textsuperscript{\textdagger} & 6.3 & 0.7 & 1.7 & 8.7 \\
    FlowGuide (\textbf{ours}) & \textbf{2.3} & \textbf{0.0} & \textbf{1.3} & \textbf{3.7} \\
    \bottomrule
  \end{tabular}
\end{table}

CARLA counts all vehicle types in a single category, so \cref{tab:lav_collisions} breaks the collisions with moving actors down by class, using our additional simulation logs. FlowGuide reduces these collisions by 57\% ($p<0.05$), with almost two thirds fewer cyclist collisions and no motorcyclist hit. In LAV, two-wheelers enter from crossing scenarios and cut across the ego path, while cars are mostly background traffic. The gain thus lands where anticipating motion matters most, in line with the attention analysis in \cref{subsec:interp}.

\subsection{Ablation Study} \label{subsec:ablation_study}

\subsubsection{\textbf{Flow Injection Strategies}} \label{flow_strategy} To verify that the gain comes from anticipating motion rather than from using flow as input, we vary only how flow enters the driving backbone (\cref{tab:abl_flow_usage}). Concatenating the observed flows as input channels, without attention or prediction, falls 11 DS ($-21\%$) below the no-flow TCP baseline. The policy infers its own speed from the flow and stalls once the flow is zero, the known inertia problem of imitation learning~\cite{codevilla2019exploring}. In contrast, every row that predicts future flow exceeds the baseline in DS and RC. Without arbitration, the flow network and the FlowGuide planner already gain +5 and +3 DS, and the planner reaches the highest RC (+6), but neither brakes on the anticipated motion by itself (\cref{subsec:arbitration}). Only with the hazard arbitration does the model brake on it, which raises IS by 0.16 and the gain to +15 DS ($+28\%$). Supervising the flow head on observed instead of future frames, with everything else unchanged, also lowers infractions (+0.09 IS) but holds the car back ($-7$ RC), leaving no DS gain. This is because the head only sees motion already under way. 
On TCP, an image-only hazard head with the arbitration shows the same pattern (+0.11 IS, $-14$ RC, no DS gain). This variant still collides with vehicles at almost twice FlowGuide's rate per km. Only the hazard head on predicted future motion, with grounded flow attention, lowers infractions without holding the car back. Neither the flow as input nor the observed-flow target reproduces the gain, which comes from anticipating future motion.

\begin{table}[!t]
\caption{\small Isolating the source of the gain on LAV. All rows build on the same TCP backbone, differing in how flow enters. \emph{Concat} feeds the observed flows ($t{-}3{:}t$) as extra input channels, with no attention and no prediction. \emph{Flow network} adds the future-flow predictor and flow-guided attention to the backbone. \emph{FlowGuide planner} adds the hazard head as a planner input, and \emph{+ arbitration} applies the hazard arbitration at inference (our full model). \emph{Observed-flow target} is the full model with the flow head supervised on $t{-}3{:}t$ instead of $t{+}1{:}t{+}4$.
\emph{TCP + image hazard head + arbitration} equips the frozen TCP with an image-only hazard head, using the onset labels and arbitration of our full model.}
\label{tab:abl_flow_usage}
\centering
\resizebox{\columnwidth}{!}{
\begin{tabular}
{
    @{}
    l
    >{\centering\arraybackslash}p{1.6cm}
    >{\centering\arraybackslash}p{1.6cm}
    >{\centering\arraybackslash}p{1.6cm}
    @{}
  }
\toprule
\textbf{Flow usage} & \textbf{DS} (\%) $\uparrow$ & \textbf{RC} (\%) $\uparrow$ & \textbf{IS} $[0,1]$ $\uparrow$ \\
\midrule
Reproduced TCP (no flow)                       & 53.2 $\pm$ 3.2 & 84.9 $\pm$ 4.9 & 0.63 $\pm$ 0.02 \\
\midrule
Concat (no att., no forecasting)               & 42.2 $\pm$ 1.8 & 71.1 $\pm$ 1.9 & 0.62 $\pm$ 0.01 \\
Flow network (no hazard head, no arbitration)  & 57.8 $\pm$ 1.7 & 87.6 $\pm$ 0.6 & 0.68 $\pm$ 0.02 \\
FlowGuide planner (no arbitration)             & 56.1 $\pm$ 1.1 & \textbf{91.2} $\pm$ 1.2 & 0.62 $\pm$ 0.01 \\
\midrule
FlowGuide planner + arbitration (\textbf{ours}) & \textbf{68.2} $\pm$ 1.7 & 88.9 $\pm$ 1.9 & \textbf{0.78} $\pm$ 0.02 \\
\quad observed-flow target ($t{-}3{:}t$)       & 53.2 $\pm$ 1.5 & 77.7 $\pm$ 1.1 & 0.72 $\pm$ 0.03 \\
\midrule
TCP + image hazard head + arbitration (no flow) & 50.5 $\pm$ 4.3 & 71.3 $\pm$ 8.7 & 0.74 $\pm$ 0.05 \\
\bottomrule
\end{tabular}
}
\end{table}

\begin{table}[!t]
\caption{\small Attention grounding. Lift with 95\% confidence interval (CI) over route resamples. No attention loss: $\lambda_{\mathrm{att}}=0$.}
\label{tab:attention}
\centering
\resizebox{\columnwidth}{!}{
\begin{tabular}{l cccc}
\toprule
Map & Lift [CI] & IoU & SC & GTC \\
\midrule
Ours, flow attention       & \textbf{1.16} [1.14, 1.19] & \textbf{0.132} & \textbf{0.185} & \textbf{0.484} \\
Ours, no attention loss    & 1.02 [1.02, 1.02] & 0.027 & 0.154 & 0.040 \\
TCP, attention             & 1.03 [1.02, 1.05] & 0.051 & 0.127 & 0.116 \\
\bottomrule
\end{tabular}
}
\end{table}

\begin{figure*}[!t]
\centering
% Row 1, with the column titles above
\begin{minipage}[b]{0.32\textwidth}
  \centering
  \textbf{Input}\\[0.3em]
  \includegraphics[width=\textwidth]{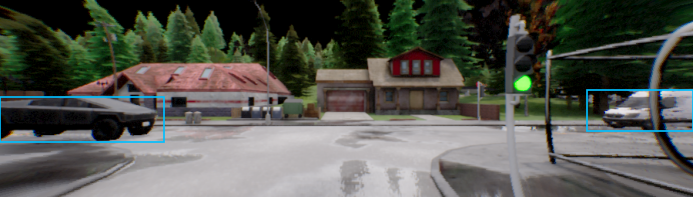}
\end{minipage}
\begin{minipage}[b]{0.32\textwidth}
  \centering
  \textbf{FlowGuide (ours)}\\[0.3em]
  \includegraphics[width=\textwidth]{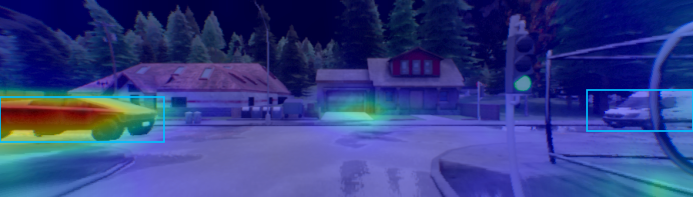}
\end{minipage}
\begin{minipage}[b]{0.32\textwidth}
  \centering
  \textbf{TCP}\\[0.3em]
  \includegraphics[width=\textwidth]{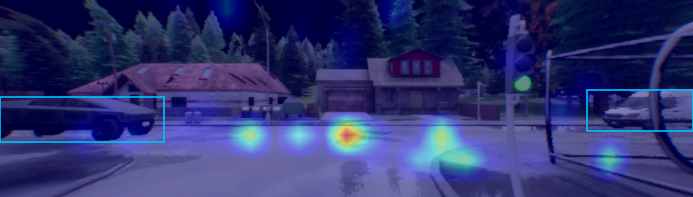}
\end{minipage}

\vspace{2pt}

% Row 2
\begin{minipage}[b]{0.32\textwidth}
  \centering
  \includegraphics[width=\textwidth]{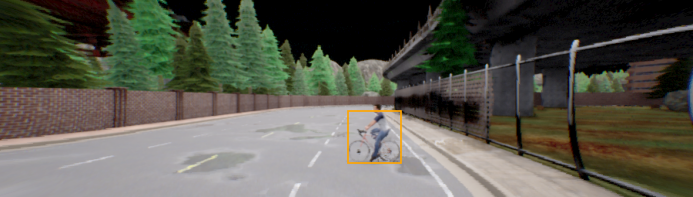}
\end{minipage}
\begin{minipage}[b]{0.32\textwidth}
  \centering
  \includegraphics[width=\textwidth]{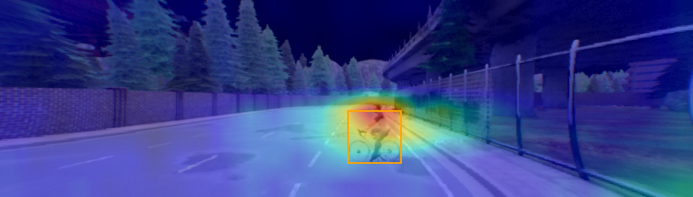}
\end{minipage}
\begin{minipage}[b]{0.32\textwidth}
  \centering
  \includegraphics[width=\textwidth]{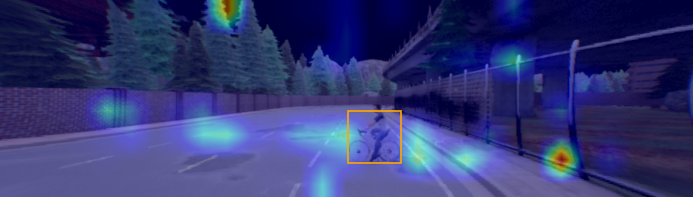}
\end{minipage}

\vspace{2pt}

% Row 3
\begin{minipage}[b]{0.32\textwidth}
  \centering
  \includegraphics[width=\textwidth]{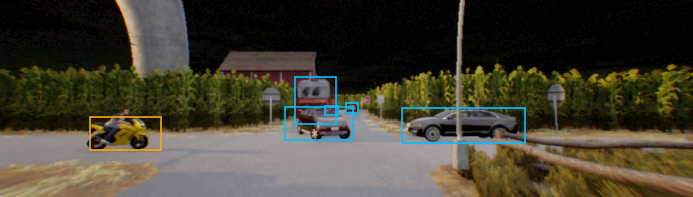}
\end{minipage}
\begin{minipage}[b]{0.32\textwidth}
  \centering
  \includegraphics[width=\textwidth]{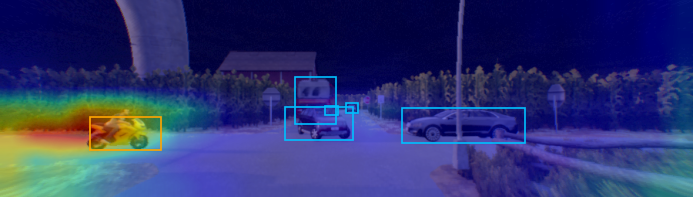}
\end{minipage}
\begin{minipage}[b]{0.32\textwidth}
  \centering
  \includegraphics[width=\textwidth]{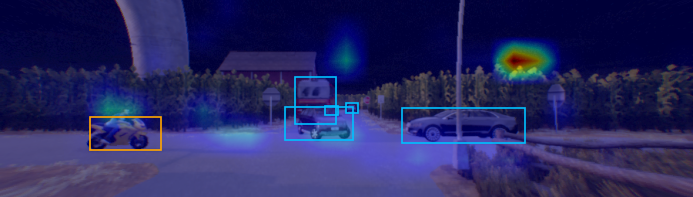}
\end{minipage}
\caption{\small \textbf{Attention before the expert brakes in hazardous driving scenarios.} From left to right: input image with the boxes of traffic actors, FlowGuide's flow attention, and TCP's trajectory-guided attention used for its action prediction. The flow attention lies on the actors, whereas TCP's attention remains largely off them.}
\label{fig:attention_vis}
\end{figure*}

\subsubsection{\textbf{Interpretability Analysis}} \label{subsec:interp}
\cref{tab:attention} compares the flow attention of FlowGuide with the attention of TCP (\cref{subsec:att_metrics}). The flow attention places 16\% more mass on the braking actor than the model's own average map, whereas TCP's attention shows no such shift. Against the boxes of traffic actors, the flow attention covers 4$\times$ more of the ground truth than TCP's attention (GTC) and also attains higher IoU and SC. IoU and SC are low for all maps, as the coarse maps highlight regions larger than the small actor boxes (e.g., FlowGuide in \cref{fig:attention_vis}, rows 2 and 3). GTC is therefore the most informative of the three.
The attention is anticipatory. A breakdown by lead time (not shown) gives a lift of 1.20 at 2\,s before the brake and 1.13 at 0.5\,s, so the braking actor is attended throughout the prediction horizon. Per class, the lift is highest for cyclists (1.26), the class in which the closed-loop gain concentrates (\cref{tab:lav_collisions}). FlowGuide's own trajectory-guided attention remains at TCP's level, so the grounding is a property of the flow attention rather than of the retrained backbone. Without the attention loss ($\lambda_{\mathrm{att}}=0$, \cref{subsec:training}), the flow attention no longer follows the scene: its lift drops to 1.02, while its IoU and GTC fall to those of its own average map. The loss, whose target is the change of flow over the horizon and needs no object-level annotations, is therefore what grounds the attention. The closed-loop result agrees with the open-loop evidence, as under the same arbitration the driving performance of the model without this loss falls to the baseline level (52.0 DS, with +0.10 IS and $-9$ RC). A likely reason is that the hazard head then receives less information about the actors, so it triggers the brake less precisely, causing more blocks and timeouts.
\cref{fig:attention_vis} shows the flow attention on validation frames within 2\,s before the expert brakes. In contrast to the baseline, our model's flow attention focuses on safety-critical traffic actors.
The same predicted motion that grounds the attention is what the hazard head reads, so the policy attends to and brakes on one inspectable signal.

\subsection{Inference Cost} \label{subsec:cost}
FlowGuide targets sensor-light, on-vehicle deployment. \cref{tab:inference_cost} therefore reports its full inference cost, including the frozen RAFT~\cite{teed2020raft}, on a single NVIDIA RTX 3090 (mean over 1000 frames). The learned part (flow encoder, future-flow prediction branch and flow-guided attention) adds 30\,M parameters over TCP and runs in 19.1\,ms, while RAFT dominates with 32.8\,ms. At 61\,M parameters, the full model remains well below multi-sensor agents (82\,M to 166\,M~\cite{jia2023think}) and far below language-model policies (1\,B to 7\,B~\cite{renz2025simlingo,shao2024lmdrive}).

\begin{table}[!t]
\caption{\small Inference cost on a single RTX 3090. The learned part is FlowGuide without the frozen RAFT, which runs with 6 refinement iterations; the full row is the deployed pipeline.}
\label{tab:inference_cost}
\centering
\resizebox{\columnwidth}{!}{
\begin{tabular}{lccc}
\toprule
Model & Latency (ms) & GMACs & Params (M) \\
\midrule
TCP baseline~\cite{wu2022trajectory} & 6.6  & 17.1  & 25.8 \\
\midrule
FlowGuide (learned part, w/o RAFT)  & 19.1 & 69.0  & 55.8 \\
Pretrained RAFT (frozen, 6 iters)   & 32.8 & 118.5 & 5.3  \\
\cmidrule(lr){1-4}
FlowGuide (full, w/ RAFT)           & 51.9 & 187.5 & 61.1 \\
\bottomrule
\end{tabular}
}
\end{table}

\subsection{Limitations} \label{sec:limitations}
FlowGuide is developed for monocular policies and tested on one backbone. This is a deliberate design choice: the study varies one factor, the future motion supervision, with everything else fixed. The flow targets come from the camera frames and the hazard onset labels from the expert's brake signal, so the recipe applies in principle to any driving log.
The transfer of the method to real-world data and whether multi-sensor or LLM planners benefit in the same way are not tested here.
One case bounds the method: the observed flow carries no cue for an actor that has not yet moved, so a stationary one is left to the image features, as in the baseline. At inference, FlowGuide depends on a frozen RAFT flow estimator for the observed flow, which dominates the inference cost (\cref{tab:inference_cost}).

%% file: sec/5_conclusion.tex
\section{Conclusion}
\label{sec:conclusion}
We study whether a monocular driving policy becomes safer and easier to inspect when it learns to predict the future motion around it. FlowGuide forecasts future optical flow and uses this prediction in two ways: to guide where the policy looks and to decide when it brakes. With this design, a monocular imitation policy moves substantially closer to its privileged expert, reaching its infraction score, and the gain carries over to a second benchmark. 
The benefit lies in where the motion is heading, not in the motion already seen. Feeding the observed flows to the backbone as an additional input lowers the driving score, and supervising FlowGuide on observed instead of future flow removes the gain. Since imitation alone does not teach a policy to brake before its expert, the hazard arbitration turns the anticipated hazard into early braking, which reduces infractions. For inspection, the flow attention is grounded on the actor the expert will brake for, from 2\,s before the brake, without object-level supervision. Collisions with moving actors, the ones this attention focuses on, are more than halved. The hazard probability that initiates the brake is read from the same flow forecast, so attention and braking rest on one inspectable motion signal. More broadly, our results suggest that anticipation can be learned from a driving log's next frames and the expert's own brake signal, without heavier sensor setups or larger models. Future work will replace RAFT at inference with a lighter flow estimator and study how FlowGuide transfers to real-world driving data.

\section*{Acknowledgment}
The authors used Claude (Anthropic) for linguistic refinement. All AI-assisted revisions were reviewed by the authors, who take full responsibility for the manuscript.